\documentclass[10pt,twocolumn,letterpaper]{article}

\usepackage[pagenumbers]{cvpr} 

\usepackage{multirow}
\usepackage{colortbl}
\definecolor{lightgreen}{rgb}{0.88,1,0.88}

\definecolor{cvprblue}{rgb}{0.21,0.49,0.74}
\usepackage[
    breaklinks,
    colorlinks,
    allcolors=cvprblue
]{hyperref}

\title{Seeing the Unseen: Harnessing the Contextual Potential of SAM3 for Infrared Small Target Detection via Attribute Evidence}
\author{
    Wen Guo$^{1}$ \quad
    Fulong Cai$^{1}$ \quad
    Wuzhou Quan$^{2}$\thanks{Corresponding author.} \quad
    Mingqiang Wei$^{2}$ \\
    $^{1}$Shandong Technology and Business University \\
    $^{2}$Nanjing University of Aeronautics and Astronautics \\
    {\tt\small wguo@sdtbu.edu.cn \quad 2024410008@sdtbu.edu.cn \quad
    q.wuzhou@gmail.com \quad mingqiang.wei@gmail.com}
}

\begin{document}

\maketitle

\begin{abstract}
Infrared small target detection remains challenging due to the limited appearance cues of weak and spatially compact targets, making contextual discrimination essential for distinguishing targets from complex backgrounds.
Large-scale vision foundation models, such as Segment Anything Model (SAM), offer rich pretrained representations that may capture transferable scene structures and contextual relationships.
However, their broad visual perception capabilities do not directly translate into effective infrared small target localization.
In this work, we explore how task-specific infrared evidence can harness the contextual potential of frozen SAM3 representations for small target detection.
Specifically, we develop three attribute-oriented pathways to model local contrast, background-relative deviation, and scale-dependent responses, providing complementary evidence for target discrimination.
Their fused evidence representation modulates the frozen scene context extracted by SAM3, while a progressive coarse-to-fine decoder propagates the modulated context and incorporates infrared features and evidence across resolutions for pixel-level prediction.
Experiments on IRSTD-1K and SIRST-UAVB demonstrate that attribute-evidence conditioning enables effective utilization of frozen SAM3 representations and achieves competitive performance on infrared small target segmentation.
Code will be released.
\end{abstract}
\section{Introduction}
\label{sec:intro}
Infrared small target detection (IRSTD) presents a distinct visual recognition challenge.
Due to their limited spatial extent, weak contrast, and insufficient appearance cues, infrared small targets often lack the distinctive shapes, textures, and semantic characteristics required for recognition \cite{Zhang2022ISNet,Lin2024ContrastShape}.
It therefore relies heavily on contextual discrimination: determining whether a weak local response corresponds to a real target or merely reflects variations of the background \cite{Dai2021ACM,Huang2025TextIRSTD}.
Existing IRSTD methods addressed this challenge through local contrast, background suppression, and multi-scale contextual reasoning \cite{Gao2013IPI,Dai2021ACM,Liu2024MSHNet}.

Recent advances in large-scale pretrained visual models offer new opportunities for exploiting contextual information in IRSTD.
Through extensive pretraining on diverse visual data, these models acquire rich representations that capture not only object-level appearance but also broader scene structures and contextual relationships \cite{Kirillov2023SAM,Ravi2025SAM2}.
In particular, the evolution from Segment Anything Model (SAM) to SAM3 has expanded promptable segmentation toward a more comprehensive visual perception framework, integrating concept-level detection, segmentation, and tracking \cite{Carion2026SAM3}.
Such capabilities make SAM3 a powerful model for investigating whether general-purpose visual representations can provide transferable contextual information for IRSTD.
Although infrared imagery differs substantially from RGB imagery in appearance and imaging characteristics \cite{Zhang2024IRSAM,Zhang2025SAIST}, the underlying scenes may still share contextual structures.

\begin{figure}[t]
    \centering
    \includegraphics[width=0.95\columnwidth]{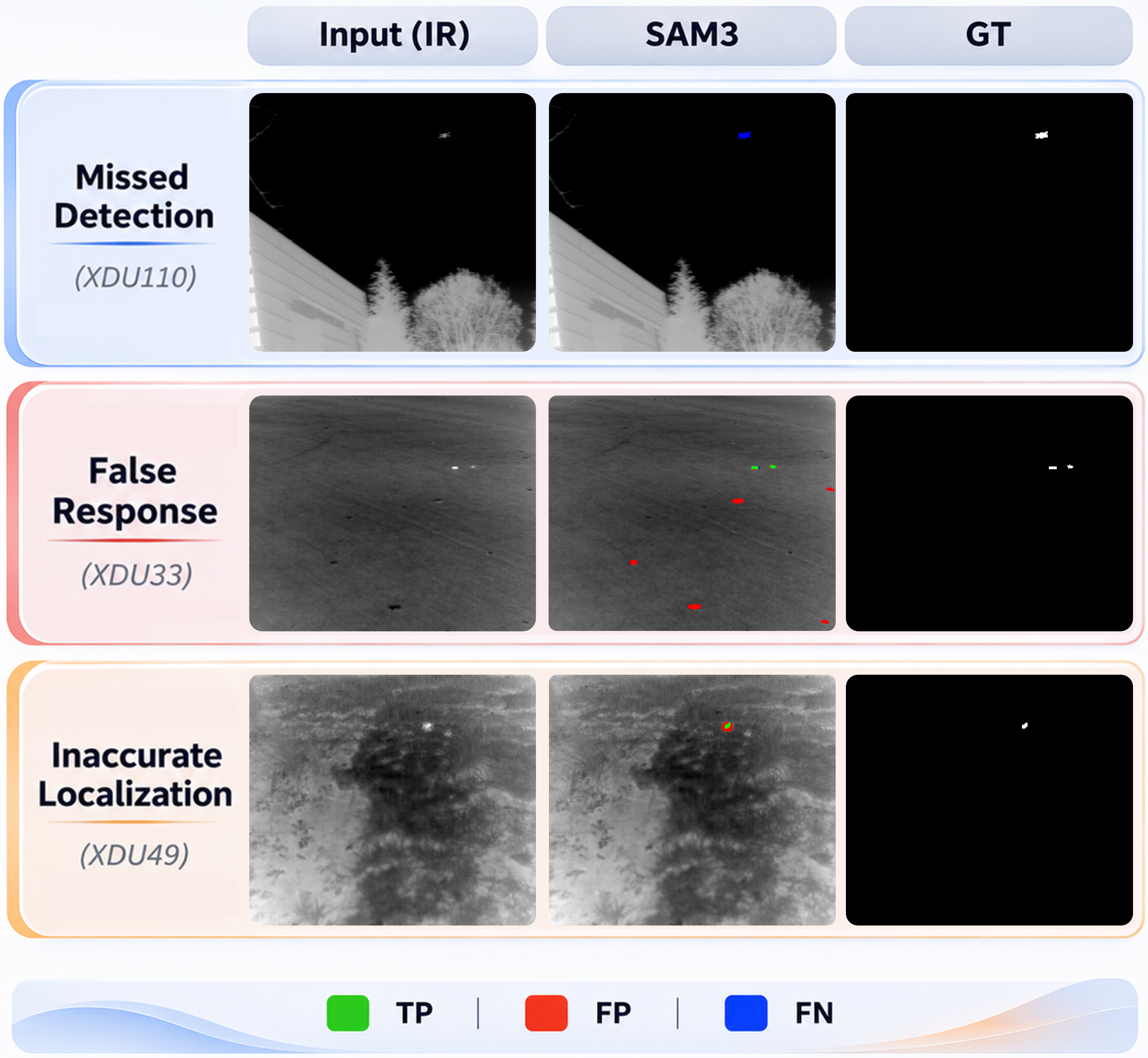}
    \caption{
        Representative limitations of native SAM3 for infrared small target detection.
        TP, FP, and FN denote true positives, false positives, and false negatives, respectively.
    }
    \label{fig:sam3_failure}
\end{figure}

Nevertheless, broader visual perception capabilities do not necessarily guarantee effective target localization.
Such models may not be directly suited to extremely weak and spatially compact targets.
Consistent with this concern, our preliminary experiments reveal that the native segmentation mechanisms of SAM3 struggle with infrared small targets, exhibiting missed detections, background-induced false responses, and inaccurate localization, as illustrated in Fig.~\ref{fig:sam3_failure}.
These observations highlight a gap between the broad visual perception capabilities of SAM3 and the fine-grained contextual discrimination required for infrared small target detection.
While pretrained visual representations may capture rich scene context, their use in native segmentation may not sufficiently emphasize the subtle local cues needed to distinguish infrared small targets from the background.

This observation motivates us to investigate whether the general scene representations learned by SAM3 can be harnessed to identify weak infrared targets through task-specific contextual evidence.
We hypothesize that, despite the limited appearance information of infrared small targets, their local contrast, deviation from surrounding background patterns, and scale-dependent responses provide complementary cues for target discrimination.
These task-specific attributes may guide the use of pretrained visual representations, allowing target-relevant contextual information to be better exploited for infrared small target detection.

To this end, we propose an \underline{A}ttribute-\underline{E}vidence-\underline{C}onditioned (AEC) framework that exploits frozen SAM3 visual representations for infrared small target detection.
Specifically, Infrared Evidence Modeling (IEM) employs three specialized pathways to capture contrast-, deviation-, and scale-oriented evidence and fuse them into a unified infrared representation.
Evidence-Guided Context Modulation (ECM) then uses this evidence to regulate the frozen scene context extracted by SAM3, providing task-specific guidance for contextual feature utilization.
Progressive Evidence Decoding (PED) subsequently propagates the modulated context through a coarse-to-fine decoder while progressively incorporating infrared features and evidence to produce pixel-level target predictions.
By coupling infrared-specific evidence with pretrained scene context, our approach bridges general-purpose visual representations and the fine-grained contextual discrimination required for infrared small target detection.
\section{Related Work}
\subsection{Infrared Small Target Detection}
Traditional IRSTD methods exploited handcrafted assumptions about target-background differences.
Morphological filtering enhanced local intensity peaks \cite{Bai2010TopHat}, while IPI separated sparse targets from low-rank backgrounds \cite{Gao2013IPI}.
Such priors can be unreliable when structured clutter produces target-like responses.

Learning-based approaches instead seek discriminative infrared representations. 
MDvsFA balanced missed detections and false alarms through adversarial learning \cite{Wang2019MDvsFA}. 
ACM employed asymmetric contextual modulation \cite{Dai2021ACM}, whereas RKformer combined convolutional features with Transformer attention for local and long-range modeling \cite{Zhang2022RKformer}.
ISNet introduced edge and shape modeling \cite{Zhang2022ISNet}; DNANet and UIU-Net enhanced multiscale feature interaction \cite{Li2023DNANet,Wu2023UIUNet}, while MTMLNet explored detection and segmentation through multi-task mutual learning \cite{Yang2025MTMLNet}.
Contrast-enhanced shape learning further explored complementary appearance and contour cues \cite{Lin2024ContrastShape}. 
MSHNet studied scale- and location-sensitive supervision \cite{Liu2024MSHNet}, while point-supervised methods explored label evolution, Monte Carlo clustering, and progressive active learning \cite{Ying2023LESPS,Li2023MonteCarlo,Yu2025PAL}. 
IRPruneDet investigated efficient, target-preserving pruning \cite{Zhang2024IRPruneDet}.
NS-FPN investigated noise-aware feature purification \cite{Yuan2026NSFPN}, DEFANet combined edge-target collaboration with frequency-aware enhancement \cite{Du2026DEFANet}, and InvDet mitigated information loss through invertible reconstruction \cite{Yan2026InvDet}. 
ECFNet adopted coarse-to-fine region selection for high-resolution infrared target detection \cite{Fang2026ECFNet}.
These works underscore the importance of local discrimination, contextual interaction, and preservation of weak target responses.

\subsection{Foundation Models for IRSTD}
Pretrained visual foundation models offer transferable scene representations.
SAM introduced promptable image segmentation \cite{Kirillov2023SAM}, SAM2 extended it to videos \cite{Ravi2025SAM2}, and SAM3 supports concept-conditioned detection and segmentation \cite{Carion2026SAM3}. 
HQ-SAM improved fine-grained mask quality \cite{Ke2023HQSAM}, while EfficientSAM explored efficient promptable segmentation \cite{Xiong2024EfficientSAM}.
Nevertheless, such models are not specifically optimized to distinguish weak infrared targets from structurally similar background clutter.

Recent adaptations explore different forms of task guidance. 
IRSAM incorporated wavelet-based diffusion and granularity-aware decoding into a SAM-derived architecture to recover target structures \cite{Zhang2024IRSAM}. 
SAIST leveraged CLIP \cite{Radford2021CLIP} to generate scene-informed prompts for SAM-based infrared segmentation \cite{Zhang2025SAIST}. 
Beyond SAM adaptation, Text-IRSTD explored fuzzy semantic prompts and progressive cross-modal interaction \cite{Huang2025TextIRSTD}, while DGNet leveraged dual textual priors \cite{Yu2026DGNet} and ADGNet introduced asymmetric target-background guidance \cite{Wang2026ADGNet}.
In contrast, AEC uses complementary infrared attribute evidence to modulate the context extracted by a frozen SAM3 encoder, followed by progressive evidence-aware decoding.
\section{Method}
\label{sec:method}

\subsection{Overall Architecture}
\label{sec:overview}
\begin{figure*}[t]
\centering
\includegraphics[width=\textwidth]{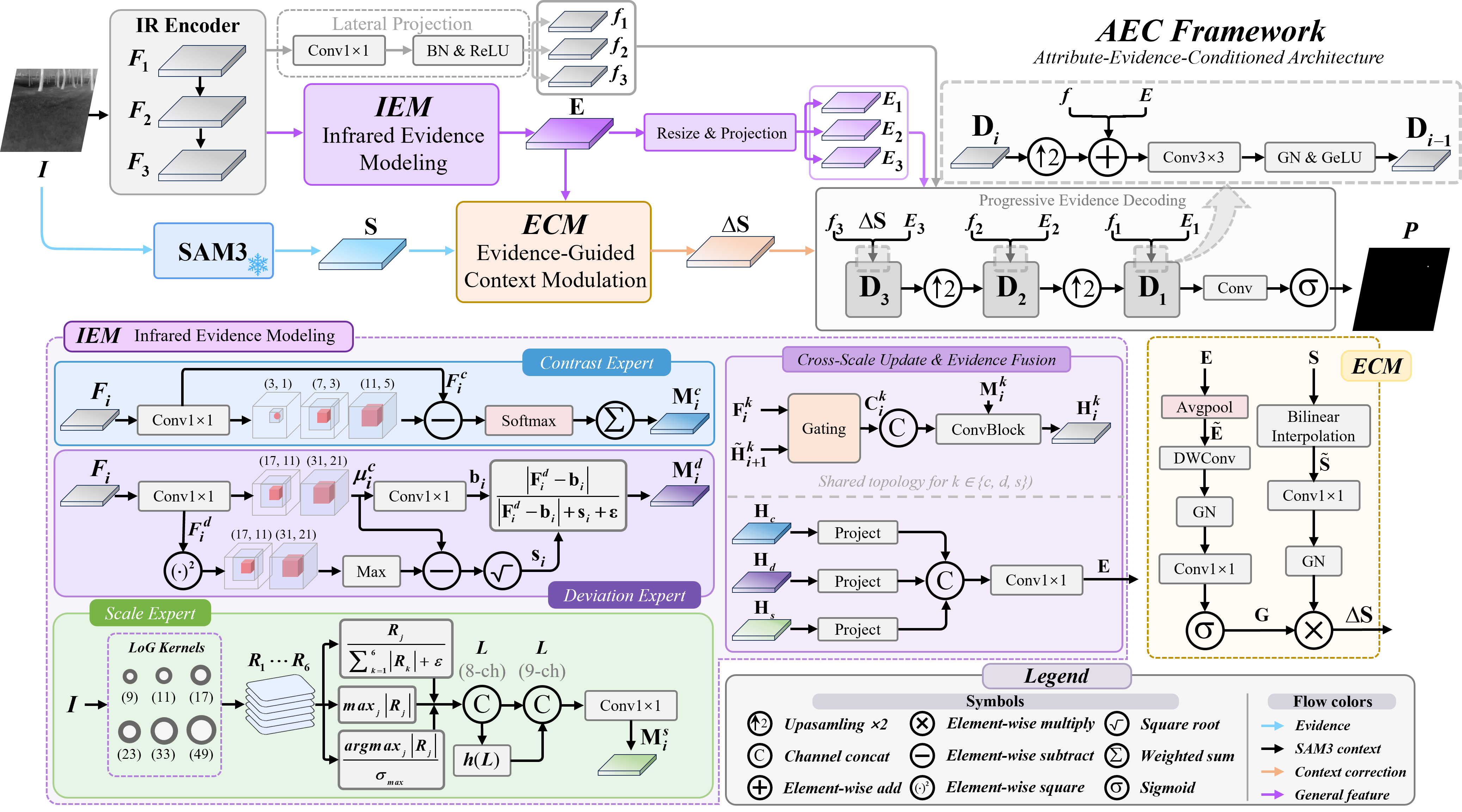}
\caption{Overall architecture of the proposed AEC framework.
IEM models complementary infrared attribute evidence.
ECM uses the evidence to modulate frozen SAM3 context.
PED progressively integrates infrared features, evidence, and contextual correction for pixel-level prediction.
}
\label{fig:overall}
\end{figure*}

To distinguish weak infrared targets from similar background responses, we use infrared attribute evidence to guide the use of foundation-model context and support spatial refinement, as illustrated in \cref{fig:overall}. 
Given an infrared image $\mathbf{I}\in\mathbb{R}^{H\times W\times 1}$, an infrared encoder extracts multi-scale features, denoted as $\{\mathbf{F}_i\}_{i=1}^{3}$. 
These features are fed into the IEM block, which models contrast, deviation, and scale responses to obtain three representations $\mathbf{H}_c$, $\mathbf{H}_d$, and $\mathbf{H}_s$. 
The scale pathway additionally receives the original infrared image $\mathbf{I}$ to compute multi-scale Laplacian-of-Gaussian responses. 
The three representations are then fused into an evidence feature $\mathbf{E}$, providing attribute-specific information for subsequent processing. 
In parallel, the same image $\mathbf{I}$ is processed by a frozen SAM3 visual encoder \cite{Carion2026SAM3} to obtain foundation-model context $\mathbf{S}$.
The ECM block takes $\mathbf{E}$ and $\mathbf{S}$ as inputs and generates a context correction $\Delta \mathbf{S}$, allowing infrared evidence to regulate the contribution of SAM3 features. 
For subsequent decoding, the multi-scale infrared features 
and fused evidence are projected into $\{\mathbf{f}_i,\mathbf{E}_i\}_{i=1}^{3}$ at the corresponding resolutions. 
The PED block first combines $\mathbf{f}_3$, $\mathbf{E}_3$, and $\Delta \mathbf{S}$ to form a coarse representation $\mathbf{D}_3$.  
At the following stages, $\mathbf{D}_{i+1}$ is progressively upsampled and refined with $\mathbf{f}_i$ and $\mathbf{E}_i$ to obtain $\mathbf{D}_i$ for $i=2,1$. 
Finally, a segmentation head maps $\mathbf{D}_1$ to pixel-level logits $\mathbf{Z}\in\mathbb{R}^{H\times W\times 1}$, from which the pixelwise target probabilities $\mathbf{P}$ are obtained.

\subsection{Infrared Evidence Modeling}
\label{sec:evidence}

The IEM block models infrared responses through local contrast, background deviation, and spatial scale.
Given $\{\mathbf{F}_i\}_{i=1}^{3}$, each branch $k\in\{c,d,s\}$ obtains projected features $\mathbf{F}_i^k$ through independent $1\times1$ convolutions.
The scale branch additionally uses the input $\mathbf{I}$.

\noindent\textbf{Contrast Evidence.}
To characterize local prominence, the contrast branch compares each feature with its surrounding annular regions.
The annular background mean and contrast measurement are computed as

\begin{equation}
\mathcal{B}_{o,r}(\mathbf{F}_i^c)
=\frac{o^2\mu_o(\mathbf{F}_i^c)-r^2\mu_r(\mathbf{F}_i^c)}{o^2-r^2},
\end{equation}
\begin{equation}
\mathbf{M}_i^c
=\sum_{j=1}^{3}\omega_{i,j}
\left[\mathbf{F}_i^c-\mathcal{B}_{o_j,r_j}(\mathbf{F}_i^c)\right].
\end{equation}

Here, $o$ and $r$ denote the outer and inner window widths, and $\mu_w$ is the local mean within a $w\times w$ window. 
We use $(o_j,r_j)\in\{(3,1),(7,3),(11,5)\}$. 
The Softmax-normalized weight $\omega_{i,j}$ determines the contribution of the $j$-th annular response at level $i$ and is learned from the current and coarser features.

\noindent\textbf{Deviation Evidence.}
Local contrast can also arise from background fluctuations.
We therefore estimate the local background statistics from the surrounding annular regions at three feature levels, with $(o_1,r_1)=(31,21)$, $(o_2,r_2)=(17,11)$, and $(o_3,r_3)=(7,5)$,
\begin{equation}
\boldsymbol{\mu}_i=\mathcal B_{o_i,r_i}(\mathbf F_i^d),
\end{equation}
\begin{equation}
\mathbf s_i=\sqrt{\max\!\left(\mathcal B_{o_i,r_i}\!\left((\mathbf F_i^d)^2\right)-\boldsymbol{\mu}_i^2,\,0\right)+\varepsilon}.
\end{equation}

Based on these statistics, we construct a learnable background reference and measure the normalized deviation as
\begin{equation}
\mathbf b_i=\operatorname{Conv}_{1\times1}(\boldsymbol{\mu}_i),
\end{equation}
\begin{equation}
\mathbf M_i^d=\frac{|\mathbf F_i^d-\mathbf b_i|}{|\mathbf F_i^d-\mathbf b_i|+\mathbf s_i+\varepsilon}.
\end{equation}

The reference $\mathbf b_i$ represents the local background, while $\mathbf s_i$ suppresses deviation responses in regions with stronger background variation.

\noindent\textbf{Scale Evidence.}
The scale branch extracts spatial structure directly from the input $\mathbf{I}$ using six fixed scale-normalized Laplacian-of-Gaussian filters \cite{Lindeberg1998ScaleSelection}, with $\sigma_j\in\{0.8,1.2,1.8,2.7,4.0,6.0\}$. 
The response at each scale and its normalization are given by

\begin{equation}
\begin{aligned}
\mathbf{R}_j
=\operatorname{Conv}_{K_{\sigma_j}}(\mathbf{I}-\overline{\mathbf{I}}),\
\widehat{\mathbf{R}}_j
=\frac{\mathbf{R}_j}{\sum_{t=1}^{6}|\mathbf{R}_t|+\varepsilon}.
\end{aligned}
\end{equation}

Here, \(\operatorname{Conv}_{K_{\sigma_j}}\) denotes convolution with the fixed LoG kernel \(K_{\sigma_j}\), \(\overline{\mathbf I}\) is the image mean, and \(\widehat{\mathbf R}_j\) is the normalized signed response.
To retain both the relative scale responses and local response strength, we compute the peak magnitude $a=\max_j|\mathbf R_j|$ and its corresponding scale $\sigma^\star=\sigma_{\arg\max_j|\mathbf R_j|}$. 
These quantities form an eight-channel scale descriptor,

\begin{equation}
\mathbf L=
[\widehat{\mathbf R}_1,\ldots,\widehat{\mathbf R}_6,
\sigma^\star/\sigma_{\max},a],
\end{equation}

where $\sigma_{\max}=6.0$. 
The selected scale indicates the strongest absolute filter response and is set to zero when the response is negligible.
A lightweight convolutional network $h$ generates a single-channel scale summary from $\mathbf L$. 
Concatenating the summary with the descriptor produces a nine-channel feature, which is resized and projected as

\begin{equation}
\mathbf M_i^s=
\operatorname{Conv}_{1\times1}
\left(\operatorname{Resize}_i
([\mathbf L,h(\mathbf L)])\right).
\end{equation}

Here, $\operatorname{Resize}_i$ uses bilinear interpolation to align the resolution with the $i$-th feature level, while the $1\times1$ convolution maps the descriptor to the corresponding channels.

\noindent\textbf{Evidence Representation and Fusion.}
The three attribute measurements $\mathbf{M}_i^k$ are integrated with multi-scale infrared context to form high-level representations.
For each branch $k\in\{c,d,s\}$, the representation from the next coarser level $\mathbf{H}_{i+1}^k$ is upsampled and projected to match the spatial resolution and channel dimension of the current level, yielding $\widetilde{\mathbf{H}}_{i+1}^k$.
The aligned coarser context is concatenated with the current branch feature $\mathbf{F}_i^k$ to generate a sigmoid gate, which adaptively controls their relative contributions,

\begin{equation}
\mathbf{g}_i^k
=\operatorname{Sigmoid}\left(
\operatorname{Conv}_{1\times1}
([\mathbf{F}_i^k,\widetilde{\mathbf{H}}_{i+1}^k])
\right),
\end{equation}
\begin{equation}
\mathbf{C}_i^k
=\mathbf{g}_i^k\odot\mathbf{F}_i^k
+(1-\mathbf{g}_i^k)\odot
\widetilde{\mathbf{H}}_{i+1}^k.
\end{equation}

Here, $[\cdot,\cdot]$ denotes channel concatenation and $\odot$ denotes element-wise multiplication.
The gate $\mathbf{g}_i^k$ balances the current feature and coarser context to produce the fused context $\mathbf{C}_i^k$.
This fused context is then concatenated with the corresponding attribute measurement $\mathbf{M}_i^k$ and processed by a convolutional block to obtain

\begin{equation}
\mathbf{H}_i^k=
\operatorname{ConvBlock}_i^k
([\mathbf{M}_i^k,\mathbf{C}_i^k]).
\end{equation}

Here, $\operatorname{ConvBlock}$ contains successive $1\times1$ and $3\times3$ convolutions with normalization and activation.
The finest-level output of each branch is denoted by $\mathbf{H}_k$, with $k\in\{c,d,s\}$.
The three high-level representations are then fused into a unified infrared evidence feature,

\begin{equation}
\mathbf{E}=\Phi_{\mathrm{fuse}}\big(
[\Phi_c(\mathbf{H}_c),\Phi_d(\mathbf{H}_d),
\Phi_s(\mathbf{H}_s)]\big),
\end{equation}

where $\Phi_c$, $\Phi_d$, and $\Phi_s$ independently project the representations into 32 channels, while $\Phi_{\mathrm{fuse}}$ maps their concatenated 96-channel feature to the 64-channel evidence $\mathbf{E}$.

\subsection{Evidence-Guided Context Modulation}
\label{sec:ecm}
Although SAM3 provides rich visual context, its general-purpose features are not specifically optimized for infrared small target detection.
Directly incorporating these features may introduce irrelevant background responses.
We therefore use the fused infrared evidence $\mathbf{E}$ to regulate the contribution of SAM3 context $\mathbf{S}$.

First, $\mathbf{E}$ and $\mathbf{S}$ are aligned to the spatial resolution of the coarsest infrared feature $\mathbf{F}_3$ through adaptive average pooling and bilinear interpolation, respectively, yielding $\widetilde{\mathbf{E}}$ and $\widetilde{\mathbf{S}}$.
We derive the gate $\mathbf{G}$ from the aligned infrared evidence $\widetilde{\mathbf{E}}$ and project the aligned SAM3 context $\widetilde{\mathbf{S}}$ to obtain $\mathbf{V}$.
\begin{equation}
\mathbf{G}
= \operatorname{Sigmoid}\!\left(
  \operatorname{Conv}_{1\times1}\!\left(
  \operatorname{GN}\!\left(
  \operatorname{DWC}_{3\times3}(\widetilde{\mathbf{E}})
  \right)\right)\right),
\end{equation}
\begin{equation}
\mathbf{V}
= \operatorname{GN}\!\left(
  \operatorname{Conv}_{1\times1}(\widetilde{\mathbf{S}})
  \right).
\end{equation}

Here, $\operatorname{DWC}$ denotes depthwise convolution and $\operatorname{GN}$ denotes group normalization \cite{Wu2018GroupNorm}. 
The gate $\mathbf{G}$ weights each channel of $\mathbf{V}$ at each spatial location.
We project the weighted context to obtain
\begin{equation}
\Delta\mathbf{S}
= \operatorname{Conv}_{1\times1}\!\left(
  \mathbf{G}\odot\mathbf{V}
  \right).
\label{eq:ecm_modulation}
\end{equation}

The decoder incorporates $\Delta\mathbf{S}$ as a signed feature correction at its coarsest stage.

\subsection{Progressive Evidence Decoding}
\label{sec:ped}
When weak targets and background clutter produce similar local infrared responses, scene context from SAM3 can help distinguish them.
PED carries this context through the decoder and combines it with infrared attribute evidence at progressively finer scales.

At each level $i$, we project $\mathbf{F}_i$ and \(\operatorname{Resize}_i(\mathbf E)\) to the same channel dimension to obtain \(\mathbf f_i\) and \(\mathbf E_i\), respectively. The lateral and interstage projections use a $1\times1$ convolution  followed by GN and GELU. At the coarsest level, the decoder incorporates the context correction $\Delta\mathbf{S}$ to form
\begin{equation}
\mathbf{D}_3 =
\operatorname{Refine}_3\left(
\mathbf{f}_3 + \mathbf{E}_3 + \Delta\mathbf{S}
\right).
\label{eq:ped_coarse}
\end{equation}
The refinement block at each level, denoted by $\operatorname{Refine}_i$, consists of two successive $3\times3$ convolutions, each  followed by GN and GELU.

At each finer level, we align the preceding decoder feature $\mathbf{D}_{i+1}$ with $\mathbf{f}_i$ by bilinear upsampling and channel projection. The aligned feature \(\widetilde{\mathbf D}_{i+1}\) carries the modulated SAM3 context forward, while \(\mathbf E_i\) supplies the fused infrared evidence directly at the current resolution.
\begin{equation}
\mathbf{D}_i =
\operatorname{Refine}_i\left(
\widetilde{\mathbf{D}}_{i+1} + \mathbf{f}_i + \mathbf{E}_i
\right), \quad i=2,1.
\label{eq:ped_refine}
\end{equation}
The finest decoder feature $\mathbf{D}_1$ is defined on the input grid. From it we obtain the single-channel segmentation logits $\mathbf{Z}$ and the pixelwise target probabilities $\mathbf{P}$.
\begin{equation}
\mathbf{Z} = \operatorname{Conv}_{1\times1}(\mathbf{D}_1),
\qquad
\mathbf{P} = \operatorname{Sigmoid}(\mathbf{Z}).
\label{eq:ped_prediction}
\end{equation}

\subsection{Learning Objectives}
\label{sec:objectives}
We use the target mask $\mathbf Y$ to supervise both the decoder logits $\mathbf Z$ and the three infrared experts. 
The total loss is
\begin{equation}
\mathcal L = \mathcal L_{\mathrm{seg}}(\mathbf Z,\mathbf Y) + \mathcal L_{\mathrm{ev}}.
\label{eq:training_objective}
\end{equation}

Before fusion, each expert applies its localization head to $\mathbf H_k$.
We write $p(x,\mathbf H_k)$ for the resulting target probability at pixel $x$.
All three predictions are supervised with binary cross-entropy, with foreground and background contributions balanced during training.
The scale branch learns from this localization term, while the contrast and deviation branches also receive the penalties defined below,
\begin{equation}
\mathcal L_{\mathrm{loc}}
=\frac{1}{3}\sum_{k\in\{c,d,s\}}\operatorname{BCE}\bigl(p(\cdot,\mathbf H_k),\mathbf Y\bigr),
\end{equation}
\begin{equation}
\mathcal L_{\mathrm{ev}}
=\mathcal L_{\mathrm{loc}}+\frac{1}{3}(\mathcal R_c+\mathcal R_d).
\end{equation}

\noindent\textbf{Contrast.}
For batches containing targets, we compare the contrast expert's predictions on the target pixels $T=\{x\mid \mathbf Y(x)=1\}$ and on their surrounding background ring $R$,
\begin{equation}
R=\left\{x\notin T\;\middle|\;\exists\,y\in T,\;\|x-y\|_{\infty}\leq 3\right\}.
\end{equation}
\begin{equation}
\mathcal R_c
= 1-\frac{\sum_{x\in T}p(x,\mathbf H_c)}{|T|+\varepsilon}
     +\frac{\sum_{x\in R}p(x,\mathbf H_c)}{|R|+\varepsilon}.
\end{equation}

\noindent\textbf{Deviation.}
We fit the background reference $\mathbf b_i$ to the infrared feature $\mathbf F_i^d$ only where the estimation window contains no target. Let $T_i$ denote the foreground set obtained by adaptively max-pooling $\mathbf Y$ to the spatial resolution of $\mathbf F_i^d$. With the window width $o_i$ from Sec.~\ref{sec:evidence}, the valid background region and the fitting loss are
\begin{equation}
B_i=\left\{x\;\middle|\;\forall\,y\in T_i,\;\|x-y\|_{\infty}>\frac{o_i-1}{2}\right\}.
\end{equation}
\begin{equation}
\mathcal R_d
=
\frac13\sum_{i=1}^{3}
\frac{
\sum_{x\in B_i}
\left\|
\mathbf b_i(x)-
\operatorname{sg}\!\left(\mathbf F_i^d(x)\right)
\right\|_1
}{
C_i|B_i|+\varepsilon
}.
\end{equation}
$C_i$ is the channel count at level $i$, and $\operatorname{sg}(\cdot)$ denotes stop-gradient. Sums are taken over the batch, with $\varepsilon=10^{-6}$.
\section{Experiments}
\label{sec:experiments}

\subsection{Experiment Details}
\label{sec:experiment_details}
\noindent\textbf{Datasets.}
We conduct experiments on two real-world infrared small target detection datasets, IRSTD-1K \cite{Zhang2022ISNet} and SIRST-UAVB \cite{Yang2025PConvSDLoss}. 
IRSTD-1K contains 1,000 infrared images with various types of small targets under complex backgrounds, including clouds, urban scenes, and sea surfaces. 
SIRST-UAVB consists of 3,000 infrared images featuring UAV targets captured under different seasonal, weather, and background conditions, with birds serving as distractors. 
For IRSTD-1K, images are resized to $256 \times 256$. For SIRST-UAVB, we use $256 \times 256$ patches for training and preserve the original resolution of $640 \times 512$ during testing.
For IRSTD-1K, 800 images are used for training and the remaining 200 for testing.
For SIRST-UAVB, 2,400 images are used for training and 600 for testing.

\noindent\textbf{Evaluation Metrics.}
We evaluate detection performance using four standard metrics: \textit{Intersection over Union ($\operatorname{IoU}$)}, \textit{normalized Intersection over Union ($\operatorname{nIoU}$)}, \textit{Probability of Detection ($P_d$)}, and \textit{False Alarm Rate ($F_a$)} \cite{Dai2021ACM,Li2023DNANet}.
The $\operatorname{IoU}$ measures the overall pixel-level overlap between predictions and ground truth, while $\operatorname{nIoU}$ averages the $\operatorname{IoU}$ across individual images. 
The $P_d$ measures the proportion of ground-truth targets successfully detected, whereas $F_a$ measures the proportion of background pixels incorrectly classified as targets relative to the total number of image pixels. 
Higher $\operatorname{IoU}$, $\operatorname{nIoU}$, and $P_d$ values indicate better performance, while lower $F_a$ is preferred.

\begin{table*}[t]
    \centering
    \footnotesize
    \caption{Quantitative comparison with state-of-the-art methods on IRSTD-1K and SIRST-UAVB. IoU, nIoU, and $P_d$ are multiplied by $10^2$, and $F_a$ by $10^6$. Runtime is reported in ms. The best and second-best results are marked in \textbf{bold} and \underline{underlined}, respectively.}
    \label{tab:main_comparison}
    \setlength{\tabcolsep}{5.5pt}
    \renewcommand{\arraystretch}{1.0}
    \begin{tabular}{lc|cccc|cccc|c}
        \toprule
        \multirow{2}{*}{\textbf{Methods}}
        & \multirow{2}{*}{\textbf{Publication}}
        & \multicolumn{4}{c|}{\textbf{IRSTD-1K}}
        & \multicolumn{4}{c|}{\textbf{SIRST-UAVB}}
        & \multirow{2}{*}{\shortstack{\textbf{Runtime}\\(ms)$\downarrow$}} \\
        \cmidrule(lr){3-6} \cmidrule(lr){7-10}
        & & IoU$\uparrow$ & nIoU$\uparrow$ & $P_d\uparrow$ & $F_a\downarrow$
          & IoU$\uparrow$ & nIoU$\uparrow$ & $P_d\uparrow$ & $F_a\downarrow$ & \\
        \midrule
        \multicolumn{11}{c}{\textbf{Handcrafted Prior-based Methods}} \\
        \midrule
        Max-Median & SPIE'99  & 6.99 & 3.05 & 65.21 & 59.73 & 1.76 & 0.75 & 54.24 & 100.68 & 37.60 \\
        Top-Hat   & IPT'06  & 10.06 & 7.44 & 75.11 & 1432 & 0.54 & 0.44 & 55.54 & 1185 & 48.46 \\
        IPI       & TIP'13    & 27.92 & 23.78 & 81.37 & 16.18 & 10.87 & 8.32 & 69.37 & 41.79 & 769.10 \\
        RIPT      & JSTARS'17 & 14.11 & 11.03 & 77.55 & 28.31 & 4.61 & 3.34 & 58.91 & 81.16 & 873.29 \\
        \midrule
        \multicolumn{11}{c}{\textbf{Deep Learning-based Methods}} \\
        \midrule
        ACMNet    & WACV'21   & 58.44 & 54.82 & 89.22 & 30.18 & 29.00 & 25.22 & 73.64 & 12.39 & 25.74 \\
        ISNet     & CVPR'22   & 64.94 & 63.79 & 89.00 & 29.06 & 23.11 & 20.46 & 76.61 & 14.22 & 32.95 \\
        UIU-Net   & TIP'23    & 65.66 & 66.94 & 92.43 & 22.04 & 49.84 & 41.18 & 70.32 & 5.81 & 35.81 \\
        DNANet    & TIP'23    & 65.85 & 66.60 & 90.91 & \underline{14.45} & 35.21 & 29.30 & 62.03 & 5.42 & 43.17 \\
        MSHNet    & CVPR'24   & 65.18 & 68.23 & \underline{94.50} & 30.28 & 48.28 & \underline{47.57} & 77.00 & \underline{4.86} & 38.89 \\
        PHFNet    & TGRS'26   & \underline{71.95} & \underline{71.18} & 93.47 & 27.46 & \underline{50.99} & 47.13 & \underline{81.41} & 5.15 & 36.52 \\
        \midrule
        \multicolumn{11}{c}{\textbf{Foundation Model-based Methods}} \\
        \midrule
        IRSAM     & ECCV'24   & 64.69 & 67.11 & 93.12 & 25.10 & -- & -- & -- & -- & 89.72 \\
        DGNet     & ACM MM'26 & 70.03 & 68.61 & 91.75 & 33.03 & -- & -- & -- & -- & 76.10 \\
        \rowcolor{lightgreen}
        \textbf{Ours} & -- & \textbf{74.13} & \textbf{71.92} & \textbf{95.87} & \textbf{12.66}
        & \textbf{60.63} & \textbf{59.56} & \textbf{90.51} & \textbf{4.43} & 69.14 \\
        \bottomrule
    \end{tabular}
\end{table*}

\noindent\textbf{Implementation Details.}
Our method is implemented in PyTorch. 
The SAM3 visual encoder is initialized from the official model checkpoint \cite{Carion2026SAM3} and remains frozen during training. 
We use the AdamW optimizer \cite{Loshchilov2019AdamW} with an initial learning rate of $1 \times 10^{-4}$ and a weight decay of $1 \times 10^{-4}$, together with a cosine learning rate scheduler. 
All models are trained for 50 epochs with a batch size of 2. 
We apply random flipping and rotation for data augmentation and maintain an exponential moving average of the model weights with a decay factor of 0.999.
Predictions are binarized at a threshold of 0.5. 
For SIRST-UAVB, sliding-window inference is performed with a window size of $256 \times 256$ and a stride of 128, averaging predicted probabilities in overlapping regions.
All learning-based methods are retrained using the same splits and evaluated for fair comparison.

\subsection{Comparison with State-of-the-Art Methods}
\label{sec:comparison}
We compare our method with four handcrafted methods (Max-Median \cite{Deshpande1999MaxMedian}, Top-Hat \cite{Zeng2006TopHat}, IPI \cite{Gao2013IPI}, and RIPT \cite{Dai2017RIPT}) and six learning-based methods (ACMNet \cite{Dai2021ACM}, ISNet \cite{Zhang2022ISNet}, UIU-Net \cite{Wu2023UIUNet}, DNANet \cite{Li2023DNANet}, MSHNet \cite{Liu2024MSHNet}, and PHFNet \cite{Li2026PHFNet}).
We also evaluate IRSAM \cite{Zhang2024IRSAM} and DGNet \cite{Yu2026DGNet}.

\noindent\textbf{Quantitative Results.}
Table~\ref{tab:main_comparison} compares the methods on IRSTD-1K and SIRST-UAVB. Handcrafted prior-based methods rely on manually designed local responses \cite{Zeng2006TopHat,Gao2013IPI}, which are easily confused with similar structures in cluttered backgrounds. 
Deep learning-based methods substantially improve detection by learning multi-scale features \cite{Li2023DNANet,Wu2023UIUNet}, but their ability to distinguish targets from background interference depends on the scene diversity covered by infrared training data. 
PHFNet \cite{Li2026PHFNet} combines local features with global interactions and achieves 71.95\% IoU on IRSTD-1K, yet reaches only 50.99\% on SIRST-UAVB. 
This gap indicates that broader feature interactions alone do not resolve the difficulty of separating weak targets from background clutter in challenging scenes.

Foundation models provide pretrained visual knowledge, but using this knowledge for weak-target localization remains challenging.
Under our evaluation settings, IRSAM \cite{Zhang2024IRSAM} and DGNet \cite{Yu2026DGNet} achieve lower IoU than PHFNet on IRSTD-1K, suggesting that access to pretrained knowledge does not automatically yield better localization.
In our reproduction experiments, neither IRSAM nor DGNet produced valid detection results on SIRST-UAVB, and their scores are therefore not reported in Table~\ref{tab:main_comparison}.
These observations highlight the difficulty of adapting Foundation Models to extremely weak infrared targets.

By contrast, our method uses infrared-specific local discriminative cues to guide the use of scene context from a Foundation Model.
It achieves the best reported results across all four detection metrics on both datasets.
On IRSTD-1K, it achieves 74.13\% IoU, exceeding PHFNet by 2.18 percentage points, and the lowest false alarm rate of $12.66\times10^{-6}$.
On SIRST-UAVB, it improves IoU and detection probability by 9.64 and 9.10 percentage points, respectively, over the best competing results, while reducing the false alarm rate to $4.43\times10^{-6}$.
These results show that improved target detection and localization are achieved without sacrificing background suppression, consistent with our use of task-specific guidance to make pretrained scene context more useful for weak-target localization.

\begin{figure*}[!t]
    \centering
    \includegraphics[width=0.85\linewidth]{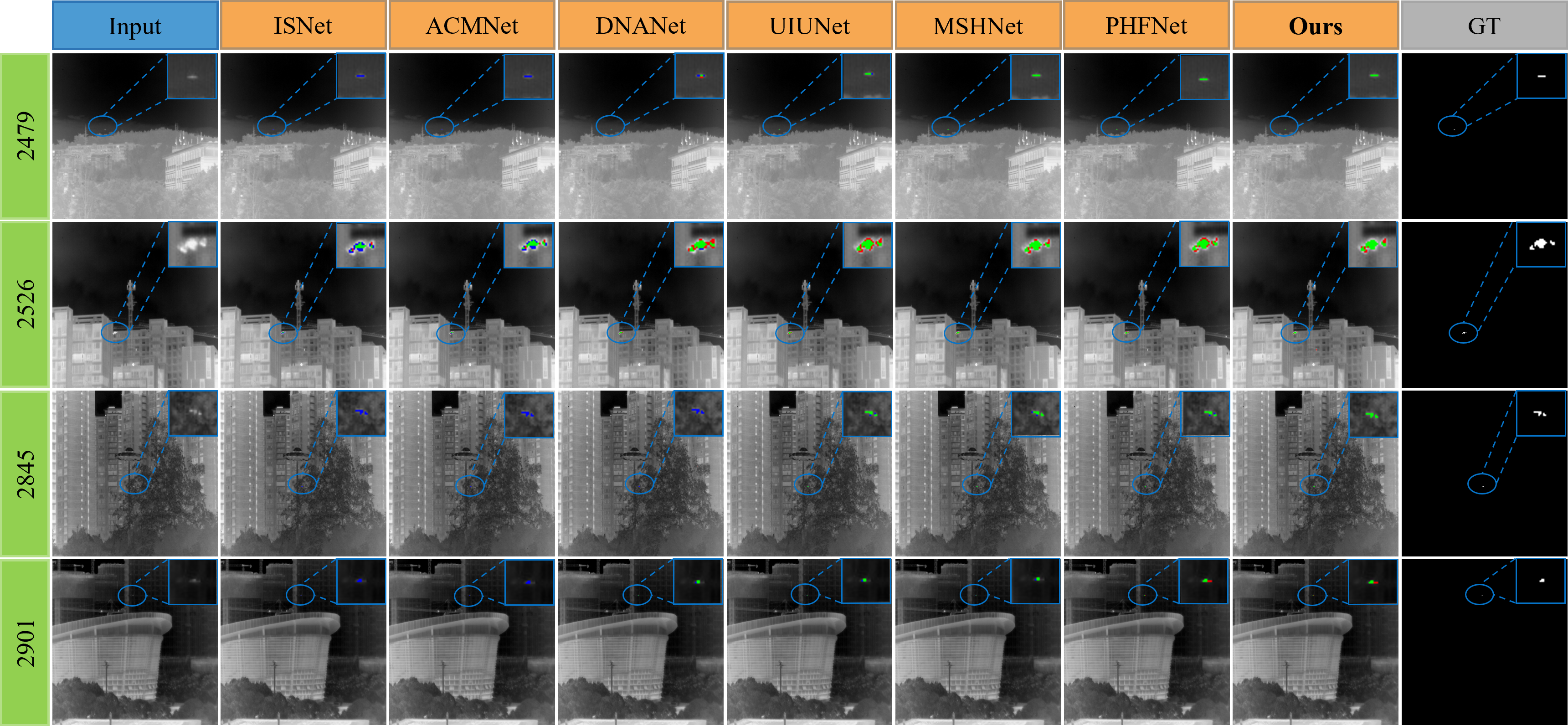}
    \caption{Qualitative comparisons on SIRST-UAVB. Green, red, and blue denote true positives (TP), false positives (FP), and false negatives (FN), respectively. Blue circles and dashed lines indicate magnified target regions. IRSAM and DGNet are omitted as neither produced valid detection results in our reproduction experiments.}
    \label{fig:sirst_uavb_vis}
\end{figure*}

\begin{figure*}[!t]
    \centering
    \includegraphics[width=0.85\linewidth]{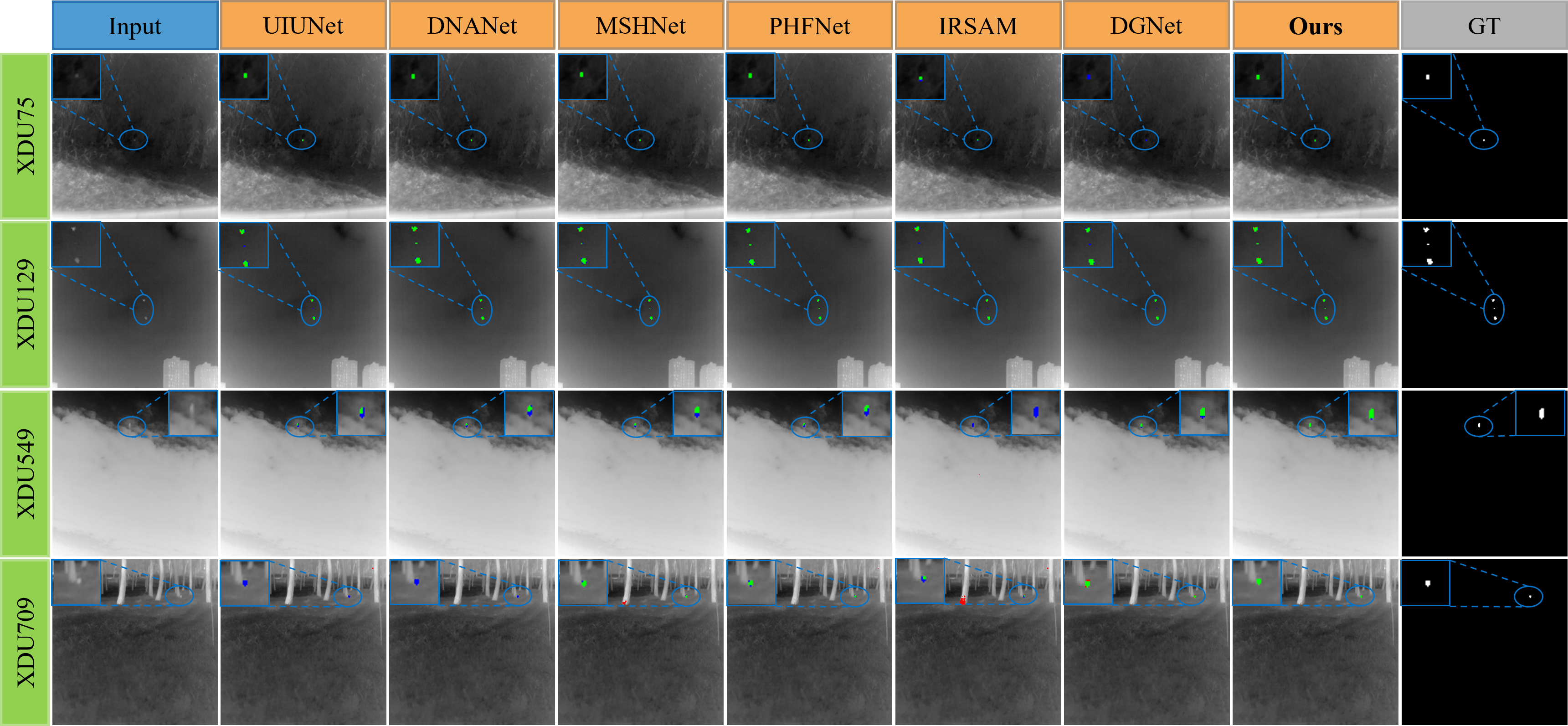}
    \caption{Qualitative comparisons on IRSTD-1K. The color coding and magnification conventions are the same as those used for SIRST-UAVB.}
    \label{fig:irstd1k_vis}
\end{figure*}

\noindent\textbf{Qualitative Analysis.}
As shown in Fig.~\ref{fig:sirst_uavb_vis}, ISNet \cite{Zhang2022ISNet} and ACMNet \cite{Dai2021ACM} exhibit noticeable missed detections in low-contrast scenes 2479 and 2845, illustrating the difficulty of retaining weak target responses in complex scenes.
Although some competing methods recover these targets, errors in target coverage remain, and DNANet also misses the target in 2845. 
In sample 2526, some methods recover much of the irregular target region but also predict neighboring background pixels as foreground.
On IRSTD-1K in Fig.~\ref{fig:irstd1k_vis}, several methods miss the smallest target in XDU129, while DGNet leaves part of the target undetected in XDU549.
XDU709 further reveals background false positives from MSHNet and IRSAM near building structures.
These examples highlight the difficulty of preserving weak targets while rejecting target-like background structures.
In contrast, our method detects weak targets more consistently while limiting background false positives.

\subsection{Ablation Studies}
\label{sec:ablation}
To assess the contribution of each module to the overall performance, we conduct systematic ablation studies on IRSTD-1K and SIRST-UAVB.

\noindent\textbf{Effectiveness of the Overall Architecture.}
We construct three ablation variants of the full model.
In w/o IEM, the contrast, deviation, and scale experts are replaced with standard CNN branches, removing the explicit attribute measurements while retaining the shared encoder and auxiliary supervision. 
The w/o ECM variant removes the SAM3 context branch and its associated modulation. 
For w/o PED, the progressive decoder is replaced with a two-layer convolutional module that aggregates the infrared, evidence, and SAM3 features at a common resolution.

\begin{table}[t]
    \centering
    \caption{Ablation study of the overall architecture on IRSTD-1K and SIRST-UAVB.}
    \label{tab:ablation_main}
    \small
    \setlength{\tabcolsep}{3pt}
    \renewcommand{\arraystretch}{1.08}
    \begin{tabular*}{0.85\columnwidth}{@{\extracolsep{\fill}}lcccc@{}}
        \toprule
        \multicolumn{5}{c}{\textbf{IRSTD-1K}} \\
        \midrule
        \textbf{Variant} & IoU$\uparrow$ & nIoU$\uparrow$ & $P_d\uparrow$ & $F_a\downarrow$ \\
        \midrule
        \textbf{Full (Ours)} & \textbf{74.13} & \textbf{71.92} & \textbf{95.87} & \textbf{12.66} \\
        w/o IEM & \underline{71.08} & 71.10 & 94.84 & 34.18 \\
        w/o ECM & 67.78 & 69.31 & 93.13 & 29.37 \\
        w/o PED & 70.76 & \underline{71.63} & \underline{95.53} & \underline{21.05} \\
        \midrule
        \multicolumn{5}{c}{\textbf{SIRST-UAVB}} \\
        \midrule
        \textbf{Full (Ours)} & \textbf{60.63} & \textbf{59.56} & \textbf{90.51} & \textbf{4.43} \\
        w/o IEM & \underline{52.56} & 52.41 & 87.84 & \underline{8.85} \\
        w/o ECM & 51.64 & \underline{52.88} & \underline{88.64} & 8.93 \\
        w/o PED & 50.16 & 49.84 & 88.50 & 10.95 \\
        \bottomrule
    \end{tabular*}
\end{table}

As shown in Tables~\ref{tab:ablation_main}, removing the ECM block results in the largest IoU degradation of 6.35 percentage points on IRSTD-1K, indicating that local infrared evidence benefits from broader scene context when background structures resemble true targets. 
Replacing the IEM block with standard CNN branches still maintains a high $P_d$ of 94.84\%, yet $F_a$ reaches 34.18, nearly three times that of the full model.
This suggests that explicit infrared attribute modeling is particularly important for distinguishing targets from similar background interference. 
In contrast, replacing the PED block preserves most target detections, with $P_d$ remaining at 95.53\%, but reduces IoU to 70.76\%, indicating less accurate target regions. 
This limitation becomes more pronounced on SIRST-UAVB, where w/o PED achieves only 50.16\% IoU and 49.84\% nIoU, the lowest among the main-block variants. 
For extremely small targets, coarse localization alone is insufficient to ensure accurate region recovery.
These findings support the need to combine infrared-specific discrimination with broader scene context and preserve discriminative information during spatial refinement.

\noindent\textbf{Effectiveness of Evidence-Guided Integration.}
We further examine the role of infrared evidence in integrating foundation-model context. 
In w/o Evidence Guidance, the SAM3 branch is retained while evidence-dependent modulation is removed.
In w/o Guided Context Fusion, the guided interaction is replaced with feature concatenation followed by a $1\times1$ convolution.

\begin{table}[t]
    \centering
    \caption{Ablation study of evidence integration, injection, and supervision on IRSTD-1K and SIRST-UAVB.}
    \label{tab:ablation_internal}
    \small
    \setlength{\tabcolsep}{3pt}
    \renewcommand{\arraystretch}{1.08}
    \begin{tabular*}{0.9\columnwidth}{@{\extracolsep{\fill}}lcccc@{}}
        \toprule
        \multicolumn{5}{c}{\textbf{IRSTD-1K}} \\
        \midrule
        \textbf{Variant} & IoU$\uparrow$ & nIoU$\uparrow$ & $P_d\uparrow$ & $F_a\downarrow$ \\
        \midrule
        \textbf{Full (Ours)} & \textbf{74.13} & \textbf{71.92} & \textbf{95.87} & \textbf{12.66} \\
        w/o Evidence Guidance & \underline{73.25} & \underline{71.49} & 95.19 & \underline{15.95} \\
        w/o Guided Context Fusion & 72.36 & 71.07 & \underline{95.53} & 19.61 \\
        w/o Multi-level Injection & 70.98 & 70.70 & 94.50 & 40.51 \\
        w/o Evidence Loss & 72.12 & 68.96 & 95.19 & 17.32 \\
        \midrule
        \multicolumn{5}{c}{\textbf{SIRST-UAVB}} \\
        \midrule
        \textbf{Full (Ours)} & \textbf{60.63} & \textbf{59.56} & \textbf{90.51} & \textbf{4.43} \\
        w/o Evidence Guidance & 54.40 & 52.28 & 87.70 & 7.79 \\
        w/o Guided Context Fusion & 55.87 & \underline{54.95} & \underline{89.13} & 7.52 \\
        w/o Multi-level Injection & 53.68 & 52.54 & 88.18 & 10.41 \\
        w/o Evidence Loss & \underline{56.43} & 54.39 & 89.08 & \underline{6.94} \\
        \bottomrule
    \end{tabular*}
\end{table}

As shown in Tables~\ref{tab:ablation_internal}, w/o Evidence Guidance achieves 73.25\% IoU on IRSTD-1K, compared with 67.78\% for w/o ECM. 
This suggests that foundation-model context provides information complementary to local infrared evidence. 
However, introducing context does not guarantee its effective use. 
On SIRST-UAVB, w/o Evidence Guidance achieves only 54.40\% IoU, whereas the full model reaches 60.63\%. 
This difference suggests that infrared evidence should regulate contextual contributions rather than simply passing SAM3 features to the decoder.
Replacing the modulation with direct concatenation reduces IoU to 72.36\% on IRSTD-1K.
Although convolutional fusion combines both sources, it does not explicitly control contextual contributions based on infrared evidence.

We also evaluate evidence injection and supervision. 
The w/o Multi-level Injection variant retains coarse-scale evidence but removes its intermediate- and fine-scale projections. 
Its $F_a$ reaches 40.51 on IRSTD-1K, substantially higher than the full model's 12.66. 
This suggests that coarse-scale evidence alone is insufficient to suppress background interference throughout spatial refinement. 
The w/o Evidence Loss variant preserves the network architecture but removes auxiliary evidence supervision.
Its nIoU decreases to 68.96\%, suggesting that the final segmentation loss alone cannot provide the same localization accuracy.
\section{Conclusion}
\label{sec:conclusion}
This paper presents AEC, an attribute-evidence-conditioned framework for infrared small target detection that harnesses frozen SAM3 visual representations.
IEM extracts and fuses complementary contrast-, deviation-, and scale-oriented evidence.
Guided by this evidence, ECM modulates SAM3 context, while PED progressively integrates the resulting context correction with multi-scale infrared features and evidence for pixel-level prediction.
Experiments on IRSTD-1K and SIRST-UAVB demonstrate the effectiveness of this design, with AEC achieving the best results among evaluated methods across all metrics.
\section*{LLM Usage Statement}
OpenAI ChatGPT was used to assist in editing and refining author-produced content during research and manuscript preparation. It was not used to generate research ideas or scientific conclusions, nor was the full manuscript submitted for reviewer-style feedback. The authors take full responsibility for all submitted content.

{
    \small
    \bibliographystyle{ieeenat_fullname}
    \bibliography{main}

@String(IJCV  = {IJCV})

@String(CVPR  = {CVPR})

@String(ICCV  = {ICCV})

@String(ECCV  = {ECCV})

@String(NIPS  = {NeurIPS})

@String(TIP   = {IEEE TIP})

@String(ACMMM = {ACM MM})

@String(ICLR  = {ICLR})

@String(PR    = {PR})

@String(AAAI  = {AAAI})

@String(WACV = {WACV})

@String(ICML = {ICML})

@article{Bai2010TopHat,
  author  = {Bai, Xiangzhi and Zhou, Fugen},
  title   = {Analysis of New Top-Hat Transformation and the Application for Infrared Dim Small Target Detection},
  journal = PR,
  volume  = {43},
  number  = {6},
  pages   = {2145--2156},
  year    = {2010},
  doi     = {10.1016/j.patcog.2009.12.023}
}

@article{Gao2013IPI,
  author  = {Gao, Chenqiang and Meng, Deyu and Yang, Yi and Wang, Yongtao and Zhou, Xiaofang and Hauptmann, Alexander G.},
  title   = {Infrared Patch-Image Model for Small Target Detection in a Single Image},
  journal = TIP,
  volume  = {22},
  number  = {12},
  pages   = {4996--5009},
  year    = {2013},
  doi     = {10.1109/TIP.2013.2281420}
}

@inproceedings{Wang2019MDvsFA,
  author    = {Wang, Huan and Zhou, Luping and Wang, Lei},
  title     = {Miss Detection vs. False Alarm: Adversarial Learning for Small Object Segmentation in Infrared Images},
  booktitle = ICCV,
  pages     = {8509--8518},
  year      = {2019}
}

@inproceedings{Dai2021ACM,
  author    = {Dai, Yimian and Wu, Yiquan and Zhou, Fei and Barnard, Kobus},
  title     = {Asymmetric Contextual Modulation for Infrared Small Target Detection},
  booktitle = WACV,
  pages     = {950--959},
  year      = {2021}
}

@inproceedings{Zhang2022ISNet,
  author    = {Zhang, Mingjin and Zhang, Rui and Yang, Yuxiang and Bai, Haichen and Zhang, Jing and Guo, Jie},
  title     = {{ISNet}: Shape Matters for Infrared Small Target Detection},
  booktitle = CVPR,
  pages     = {877--886},
  year      = {2022}
}

@article{Li2023DNANet,
  author  = {Li, Boyang and Xiao, Chao and Wang, Longguang and Wang, Yingqian and Lin, Zaiping and Li, Miao and An, Wei and Guo, Yulan},
  title   = {Dense Nested Attention Network for Infrared Small Target Detection},
  journal = TIP,
  volume  = {32},
  pages   = {1745--1758},
  year    = {2023},
  doi     = {10.1109/TIP.2022.3199107}
}

@article{Wu2023UIUNet,
  author  = {Wu, Xin and Hong, Danfeng and Chanussot, Jocelyn},
  title   = {{UIU-Net}: {U-Net} in {U-Net} for Infrared Small Object Detection},
  journal = TIP,
  volume  = {32},
  pages   = {364--376},
  year    = {2023},
  doi     = {10.1109/TIP.2022.3228497}
}

@article{Lin2024ContrastShape,
  author  = {Lin, Fanzhao and Bao, Kexin and Li, Yong and Zeng, Dan and Ge, Shiming},
  title   = {Learning Contrast-Enhanced Shape-Biased Representations for Infrared Small Target Detection},
  journal = TIP,
  volume  = {33},
  pages   = {3047--3058},
  year    = {2024},
  doi     = {10.1109/TIP.2024.3391011}
}

@inproceedings{Liu2024MSHNet,
  author    = {Liu, Qiankun and Liu, Rui and Zheng, Bolun and Wang, Hongkui and Fu, Ying},
  title     = {Infrared Small Target Detection with Scale and Location Sensitivity},
  booktitle = CVPR,
  pages     = {17490--17499},
  year      = {2024}
}

@inproceedings{Ying2023LESPS,
  author    = {Ying, Xinyi and Liu, Li and Wang, Yingqian and Li, Ruojing and Chen, Nuo and Lin, Zaiping and Sheng, Weidong and Zhou, Shilin},
  title     = {Mapping Degeneration Meets Label Evolution: Learning Infrared Small Target Detection with Single Point Supervision},
  booktitle = CVPR,
  pages     = {15528--15538},
  year      = {2023}
}

@inproceedings{Zhang2024IRPruneDet,
  author    = {Zhang, Mingjin and Yang, Handi and Guo, Jie and Li, Yunsong and Gao, Xinbo and Zhang, Jing},
  title     = {{IRPruneDet}: Efficient Infrared Small Target Detection via Wavelet Structure-Regularized Soft Channel Pruning},
  booktitle = AAAI,
  volume    = {38},
  number    = {7},
  pages     = {7224--7232},
  year      = {2024},
  doi       = {10.1609/aaai.v38i7.28551}
}

@inproceedings{Yuan2026NSFPN,
  author    = {Yuan, Maoxun and Meng, Duanni and Xi, Ziteng and Zhao, Tianyi and Zhao, Shiji and Dai, Yimian and Wei, Xingxing},
  title     = {Seeing Through the Noise: Improving Infrared Small Target Detection and Segmentation from Noise Suppression Perspective},
  booktitle = CVPR,
  pages     = {27783--27792},
  year      = {2026}
}

@inproceedings{Yan2026InvDet,
  author    = {Yan, Shule and Zhang, Zetian and Ma, Xiao and Ji, Zexuan},
  title     = {Target-Aware Invertible Encoder with Reconstruction Guidance for Infrared Small Target Detection},
  booktitle = CVPR,
  pages     = {32714--32723},
  year      = {2026}
}

@inproceedings{Kirillov2023SAM,
  author    = {Kirillov, Alexander and Mintun, Eric and Ravi, Nikhila and Mao, Hanzi and Rolland, Chloe and Gustafson, Laura and Xiao, Tete and Whitehead, Spencer and Berg, Alexander C. and Lo, Wan-Yen and Dollar, Piotr and Girshick, Ross},
  title     = {Segment Anything},
  booktitle = ICCV,
  pages     = {4015--4026},
  year      = {2023}
}

@inproceedings{Ravi2025SAM2,
  author    = {Ravi, Nikhila and Gabeur, Valentin and Hu, Yuan-Ting and Hu, Ronghang and Ryali, Chaitanya and Ma, Tengyu and Khedr, Haitham and R{\"a}dle, Roman and Rolland, Chloe and Gustafson, Laura and Mintun, Eric and Pan, Junting and Alwala, Kalyan Vasudev and Carion, Nicolas and Wu, Chao-Yuan and Girshick, Ross and Dollar, Piotr and Feichtenhofer, Christoph},
  title     = {{SAM 2}: Segment Anything in Images and Videos},
  booktitle = ICLR,
  pages     = {28085--28128},
  year      = {2025}
}

@inproceedings{Carion2026SAM3,
  author    = {Carion, Nicolas and Gustafson, Laura and Hu, Yuan-Ting and Debnath, Shoubhik and Hu, Ronghang and Suris Coll-Vinent, Didac and Ryali, Chaitanya and Alwala, Kalyan Vasudev and Khedr, Haitham and Huang, Andrew and Lei, Jie and Ma, Tengyu and Guo, Baishan and Kalla, Arpit and Marks, Markus and Greer, Joseph and Wang, Meng and Sun, Peize and R{\"a}dle, Roman and Afouras, Triantafyllos and Mavroudi, Effrosyni and Xu, Katherine and Wu, Tsung-Han and Zhou, Yu and Momeni, Liliane and Hazra, Rishi and Ding, Shuangrui and Vaze, Sagar and Porcher, Francois and Li, Feng and Li, Siyuan and Kamath, Aishwarya and Cheng, Ho Kei and Dollar, Piotr and Ravi, Nikhila and Saenko, Kate and Zhang, Pengchuan and Feichtenhofer, Christoph},
  title     = {{SAM 3}: Segment Anything with Concepts},
  booktitle = ICLR,
  pages     = {138846--138923},
  year      = {2026}
}

@inproceedings{Zhang2024IRSAM,
  author    = {Zhang, Mingjin and Wang, Yuchun and Guo, Jie and Li, Yunsong and Gao, Xinbo and Zhang, Jing},
  title     = {{IRSAM}: Advancing Segment Anything Model for Infrared Small Target Detection},
  booktitle = ECCV,
  pages     = {233--249},
  year      = {2024},
  publisher = {Springer},
  doi       = {10.1007/978-3-031-72855-6_14}
}

@inproceedings{Radford2021CLIP,
  author    = {Radford, Alec and Kim, Jong Wook and Hallacy, Chris and Ramesh, Aditya and Goh, Gabriel and Agarwal, Sandhini and Sastry, Girish and Askell, Amanda and Mishkin, Pamela and Clark, Jack and Krueger, Gretchen and Sutskever, Ilya},
  title     = {Learning Transferable Visual Models from Natural Language Supervision},
  booktitle = ICML,
  series    = {Proceedings of Machine Learning Research},
  volume    = {139},
  pages     = {8748--8763},
  year      = {2021},
  publisher = {PMLR}
}

@inproceedings{Zhang2025SAIST,
  author    = {Zhang, Mingjin and Li, Xiaolong and Gao, Fei and Guo, Jie and Gao, Xinbo and Zhang, Jing},
  title     = {{SAIST}: Segment Any Infrared Small Target Model Guided by Contrastive Language-Image Pretraining},
  booktitle = CVPR,
  pages     = {9549--9558},
  year      = {2025}
}

@inproceedings{Huang2025TextIRSTD,
  author    = {Huang, Feng and Zheng, Shuyuan and Qiu, Zhaobing and Liu, Huanxian and Bai, Huanxin and Chen, Liqiong},
  title     = {{Text-IRSTD}: Leveraging Semantic Text to Promote Infrared Small Target Detection in Complex Scenes},
  booktitle = ICCV,
  pages     = {10635--10644},
  year      = {2025}
}

@article{Lindeberg1998ScaleSelection,
  author  = {Lindeberg, Tony},
  title   = {Feature Detection with Automatic Scale Selection},
  journal = IJCV,
  volume  = {30},
  number  = {2},
  pages   = {79--116},
  year    = {1998},
  doi     = {10.1023/A:1008045108935}
}

@inproceedings{Wu2018GroupNorm,
  author    = {Wu, Yuxin and He, Kaiming},
  title     = {Group Normalization},
  booktitle = ECCV,
  pages     = {3--19},
  year      = {2018},
  doi       = {10.1007/978-3-030-01261-8_1}
}

@inproceedings{Yang2025PConvSDLoss,
  author    = {Yang, Jiangnan and Liu, Shuangli and Wu, Jingjun and Su, Xinyu and Hai, Nan and Huang, Xueli},
  title     = {Pinwheel-shaped Convolution and Scale-based Dynamic Loss for Infrared Small Target Detection},
  booktitle = AAAI,
  volume    = {39},
  number    = {9},
  pages     = {9202--9210},
  year      = {2025},
  doi       = {10.1609/aaai.v39i9.32996}
}

@inproceedings{Loshchilov2019AdamW,
  author    = {Loshchilov, Ilya and Hutter, Frank},
  title     = {Decoupled Weight Decay Regularization},
  booktitle = ICLR,
  year      = {2019},
  url       = {https://mlanthology.org/iclr/2019/loshchilov2019iclr-decoupled/}
}

@article{Dai2017RIPT,
  author  = {Dai, Yimian and Wu, Yiquan},
  title   = {Reweighted Infrared Patch-Tensor Model With Both Nonlocal and Local Priors for Single-Frame Small Target Detection},
  journal = {IEEE Journal of Selected Topics in Applied Earth Observations and Remote Sensing},
  volume  = {10},
  number  = {8},
  pages   = {3752--3767},
  year    = {2017},
  doi     = {10.1109/JSTARS.2017.2700023}
}

@article{Li2026PHFNet,
  author  = {Li, Longteng and Guo, Liang and Li, Xinchen and Jiang, Xinrui and Wang, Xuan and Jing, Dan and Wei, Kai and Jin, Kai and Xing, Mengdao},
  title   = {{PHFNet}: A Parallel Hybrid Fusion Network With Linear Attention for Infrared Small Target Detection},
  journal = {IEEE Transactions on Geoscience and Remote Sensing},
  volume  = {64},
  pages   = {5006217},
  year    = {2026},
  doi     = {10.1109/TGRS.2026.3687647}
}

@inproceedings{Yu2026DGNet,
  author    = {Yu, Chenglong and Xu, Mingzhu and Wang, Jing and Wang, Tongtong and Miao, Pingping and Nie, Liqiang},
  title     = {{DGNet}: Dual-Knowledge Guided Network for Infrared Small Target Detection},
  booktitle = ACMMM,
  pages     = {13714--13723},
  year      = {2026},
  doi       = {10.1145/3767308.3836149}
}

@article{Zeng2006TopHat,
  author  = {Zeng, Ming and Li, Jianxun and Peng, Zhang},
  title   = {The Design of {Top-Hat} Morphological Filter and Application to Infrared Target Detection},
  journal = {Infrared Physics \& Technology},
  volume  = {48},
  number  = {1},
  pages   = {67--76},
  year    = {2006},
  doi     = {10.1016/j.infrared.2005.04.006}
}

@inproceedings{Deshpande1999MaxMedian,
  author    = {Deshpande, Suyog D. and Er, Meng Hwa and Venkateswarlu, Ronda and Chan, Philip},
  title     = {Max-Mean and Max-Median Filters for Detection of Small Targets},
  booktitle = {Signal and Data Processing of Small Targets 1999},
  volume    = {3809},
  pages     = {74--83},
  year      = {1999},
  publisher = {SPIE},
  doi       = {10.1117/12.364049}
}

@inproceedings{Zhang2022RKformer,
  author    = {Zhang, Mingjin and Bai, Haichen and Zhang, Jing and Zhang, Rui and Wang, Chaoyue and Guo, Jie and Gao, Xinbo},
  title     = {{RKformer}: Runge-Kutta Transformer with Random-Connection Attention for Infrared Small Target Detection},
  booktitle = ACMMM,
  pages     = {1730--1738},
  year      = {2022},
  doi       = {10.1145/3503161.3547817}
}

@article{Yang2025MTMLNet,
  author  = {Yang, Bo and Li, Fengqian and Zhao, Songliang and Wang, Wei and Luo, Jun and Pu, Huayan and Zhou, Mingliang and Pi, Yangjun},
  title   = {{MTMLNet}: Multi-Task Mutual Learning Network for Infrared Small Target Detection and Segmentation},
  journal = TIP,
  volume  = {34},
  pages   = {4414--4425},
  year    = {2025},
  doi     = {10.1109/TIP.2025.3587576}
}

@inproceedings{Du2026DEFANet,
  author    = {Du, Shuaiyuan and Xiao, Yang and Cao, Zhiguo},
  title     = {{DEFANet}: Dual-Path Edge-Target Collaboration with Frequency-Aware Enhancement for Infrared Small Target Detection},
  booktitle = AAAI,
  volume    = {40},
  number    = {5},
  pages     = {3686--3695},
  year      = {2026},
  doi       = {10.1609/aaai.v40i5.37368}
}

@inproceedings{Li2023MonteCarlo,
  author    = {Li, Boyang and Wang, Yingqian and Wang, Longguang and Zhang, Fei and Liu, Ting and Lin, Zaiping and An, Wei and Guo, Yulan},
  title     = {Monte Carlo Linear Clustering with Single-Point Supervision is Enough for Infrared Small Target Detection},
  booktitle = ICCV,
  pages     = {1009--1019},
  year      = {2023}
}

@inproceedings{Yu2025PAL,
  author    = {Yu, Chuang and Zhao, Jinmiao and Liu, Yunpeng and Zhao, Sicheng and Dai, Yimian and Yue, Xiangyu},
  title     = {From Easy to Hard: Progressive Active Learning Framework for Infrared Small Target Detection with Single Point Supervision},
  booktitle = ICCV,
  pages     = {2588--2598},
  year      = {2025}
}

@inproceedings{Ke2023HQSAM,
  author    = {Ke, Lei and Ye, Mingqiao and Danelljan, Martin and Liu, Yifan and Tai, Yu-Wing and Tang, Chi-Keung and Yu, Fisher},
  title     = {Segment Anything in High Quality},
  booktitle = NIPS,
  volume    = {36},
  pages     = {29914--29934},
  year      = {2023},
  doi       = {10.52202/075280-1303}
}

@inproceedings{Xiong2024EfficientSAM,
  author    = {Xiong, Yunyang and Varadarajan, Bala and Wu, Lemeng and Xiang, Xiaoyu and Xiao, Fanyi and Zhu, Chenchen and Dai, Xiaoliang and Wang, Dilin and Sun, Fei and Iandola, Forrest and Krishnamoorthi, Raghuraman and Chandra, Vikas},
  title     = {{EfficientSAM}: Leveraged Masked Image Pretraining for Efficient Segment Anything},
  booktitle = CVPR,
  pages     = {16111--16121},
  year      = {2024}
}

@inproceedings{Wang2026ADGNet,
  author    = {Wang, Tongtong and Xu, Mingzhu and Yu, Chenglong and Wang, Jing and Lin, Xiaohui and Guan, Weili},
  title     = {{ADGNet}: Asymmetric Dual-text Guided Network for Infrared Small Target Detection},
  booktitle = ACMMM,
  pages     = {10635--10644},
  year      = {2026},
  doi       = {10.1145/3767308.3836147}
}

@inproceedings{Fang2026ECFNet,
  author    = {Fang, Houzhang and Huang, Ruixuan and Chen, Qiuhuan and Wang, Xiaolin and Chang, Yi and Yan, Luxin},
  title     = {Denoising-Enhanced Coarse-to-Fine Infrared Small Target Detection with Attention Prior-Guided Knowledge Distillation},
  booktitle = ECCV,
  pages     = {150--168},
  year      = {2026},
  publisher = {Springer},
  doi       = {10.1007/978-3-032-37135-5_9}
}
}

\clearpage
\appendix
\maketitlesupplementary
\setcounter{figure}{0}
\setcounter{table}{0}
\setcounter{equation}{0}
\renewcommand{\thesection}{\Alph{section}}
\renewcommand{\thesubsection}{\thesection.\arabic{subsection}}
\renewcommand{\thefigure}{S\arabic{figure}}
\renewcommand{\thetable}{S\arabic{table}}
\renewcommand{\theequation}{S\arabic{equation}}

\maketitle

This supplementary material provides additional ablations of attribute-specific modeling operations (Sec.~\ref{sec:supp_experts}), visualizations of infrared attribute-oriented responses (Sec.~\ref{sec:supp_attribute_evidence}), and a sensitivity analysis of key hyperparameters (Sec.~\ref{sec:supp_hyperparameters}).
Together, these experiments examine the contributions, spatial behavior, and parameter settings of the infrared evidence modeling components in AEC.
Unless otherwise stated, the notation and experimental settings follow the main paper.

\section{Additional Ablations on Attribute Experts}
\label{sec:supp_experts}
To further evaluate the contribution of explicit attribute modeling in IEM, we replace the specialized operation in each expert with a generic CNN counterpart while preserving the three-branch architecture.
The resulting variants are denoted as C$\rightarrow$CNN, D$\rightarrow$CNN, and S$\rightarrow$CNN, corresponding to the replacement of the Contrast, Deviation, and Scale operations, respectively.
The other two experts and the remaining components of AEC, including evidence fusion, frozen SAM3, ECM, PED, and auxiliary supervision, are retained.
All variants are evaluated under the same protocol.

\begin{figure*}[t]
    \centering
    \includegraphics[width=0.8\textwidth]{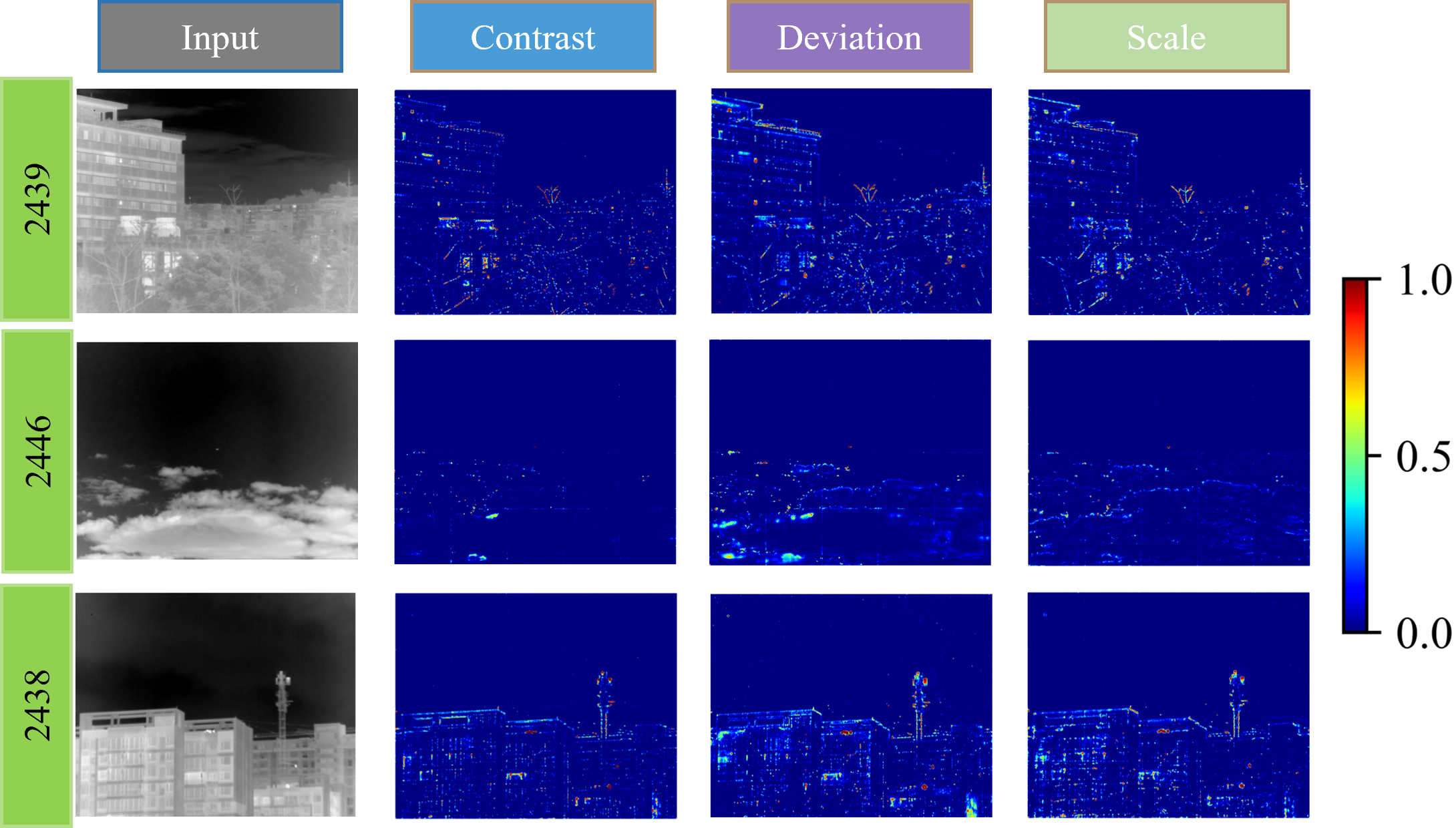}
    \caption{
        \textbf{Visualization of infrared attribute evidence on SIRST-UAVB.}
        From left to right, the columns show the infrared input and the auxiliary responses of the Contrast, Deviation, and Scale experts. The first row contains buildings and vegetation, the second row shows a cloudy scene, and the third row contains buildings and a communication tower. The attribute-oriented responses highlight local structures exhibiting target-related physical characteristics, providing task-specific cues for subsequent modulation of pretrained SAM3 context.
    }
    \label{fig:supp_attribute_evidence}
\end{figure*}

\begin{table}[htbp]
    \centering
    \caption{
        Ablation of attribute-specific operations on
        IRSTD-1K. IoU, nIoU, and $P_d$ are reported
        in \%, and $F_a$ in units of $10^{-6}$.
        The best result in each column is in bold.
    }
    \label{tab:supp_attribute_replacement}
    \small
    \setlength{\tabcolsep}{3.8pt}
    \renewcommand{\arraystretch}{1.08}
    \begin{tabular}{lcccc}
        \toprule
        \textbf{Variant}
        & IoU$\uparrow$
        & nIoU$\uparrow$
        & $P_d\uparrow$
        & $F_a\downarrow$ \\
        \midrule
        Full (AEC)
        & \textbf{74.13}
        & 71.92
        & \textbf{95.87}
        & \textbf{12.66} \\
        C$\rightarrow$CNN
        & 73.12 & 71.62 & 95.19 & 35.02 \\
        D$\rightarrow$CNN
        & 71.57 & \textbf{72.23} & 95.53 & 26.47 \\
        S$\rightarrow$CNN
        & 72.47 & 71.76 & 95.53 & 31.28 \\
        \bottomrule
    \end{tabular}
\end{table}

As shown in Table~\ref{tab:supp_attribute_replacement},
replacing the Contrast, Deviation, and Scale operations reduces IoU by 1.01, 2.56, and 1.66 percentage points, respectively.
The full model also achieves the highest $P_d$ and lowest $F_a$ among the evaluated variants, while D$\rightarrow$CNN yields a slightly higher nIoU.

These results demonstrate the value of explicitly modeling local contrast, background-relative deviation, and scale-dependent responses within IEM.
Compared with generic convolutional extraction, the attribute-specific operations provide more effective representations for the complete AEC framework, supporting the use of infrared attribute evidence to guide pretrained scene-context utilization.

\begin{table*}[htbp]
    \centering
    \caption{
    Sensitivity to spatial neighborhood configurations
    on IRSTD-1K.
    $(o,r)$ denotes the outer and inner window widths.
    IoU, nIoU, and $P_d$ are reported in \%,
    and $F_a$ in units of $10^{-6}$.
}
    \label{tab:supp_spatial_sensitivity}
    \footnotesize
    \setlength{\tabcolsep}{2pt}
    \renewcommand{\arraystretch}{1.15}

    \begin{minipage}[c]{0.485\textwidth}
        \centering
        \textbf{Contrast Expert}\par\vspace{5pt}
        \begin{tabular*}{\linewidth}{
            @{\extracolsep{\fill}}
            llcccc@{}
        }
            \toprule
            \textbf{Setting}
            & \textbf{Windows $(o,r)$}
            & IoU$\uparrow$
            & nIoU$\uparrow$
            & $P_d\uparrow$
            & $F_a\downarrow$ \\
            \midrule
            Reduced
            & $\{(3,1),(5,3),(9,5)\}$
            & 73.46
            & 71.16
            & 95.28
            & 19.10 \\

            Default
            & $\{(3,1),(7,3),(11,5)\}$
            & \textbf{74.13}
            & \textbf{71.92}
            & \textbf{95.87}
            & \textbf{12.66} \\

            Expanded
            & $\{(3,1),(9,5),(15,7)\}$
            & 73.03
            & 70.88
            & 95.44
            & 23.57 \\
            \bottomrule
        \end{tabular*}
    \end{minipage}%
    \hfill
    \rule[-13mm]{0.45pt}{26mm}%
    \hfill
    \begin{minipage}[c]{0.485\textwidth}
        \centering
        \textbf{Deviation Expert}\par\vspace{5pt}
        \begin{tabular*}{\linewidth}{
            @{\extracolsep{\fill}}
            llcccc@{}
        }
            \toprule
            \textbf{Setting}
            & \textbf{Windows $(o,r)$}
            & IoU$\uparrow$
            & nIoU$\uparrow$
            & $P_d\uparrow$
            & $F_a\downarrow$ \\
            \midrule
            Reduced
            & $\{(25,17),(13,9)\}$
            & 72.89
            & 70.76
            & 95.20
            & 22.90 \\

            Default
            & $\{(31,21),(17,11)\}$
            & \textbf{74.13}
            & \textbf{71.92}
            & \textbf{95.87}
            & \textbf{12.66} \\
            Expanded
            & $\{(37,25),(21,13)\}$
            & 72.51
            & 70.44
            & 95.55
            & 26.74 \\
            \bottomrule
        \end{tabular*}
    \end{minipage}
\end{table*}

\section{Visualization of Attribute Evidence}
\label{sec:supp_attribute_evidence}

Infrared small targets often lack distinctive appearance and semantic cues, but they may still exhibit local contrast, background-relative deviation, and scale-dependent responses. 
Infrared Evidence Modeling (IEM) captures these target-related physical attributes to provide task-specific guidance for pretrained visual representations. 
To illustrate the spatial behavior of the three attribute-oriented pathways, we visualize their auxiliary responses on SIRST-UAVB. 
We select SIRST-UAVB because it contains extremely small targets and diverse background structures, providing challenging scenes for examining the spatial responses of infrared attribute evidence.

As shown in Fig.~\ref{fig:supp_attribute_evidence}, the three experts produce spatial responses associated with the modeled infrared attributes across different scenes. 
In the first row, building boundaries, local intensity variations, and vegetation structures elicit noticeable responses. 
In the second row, the experts respond to local variations and boundaries within the cloud background, illustrating that similar attributes can arise from irregular natural structures.
In the third row, the communication tower and building contours generate prominent responses, particularly around locally contrasted structures.
These observations show that the learned attribute-oriented responses are not confined to annotated targets, but also cover background regions sharing similar local physical characteristics.

This behavior is consistent with the role of IEM in AEC. 
Rather than directly determining target identity, the three pathways provide infrared-specific attribute cues that help orient the use of general-purpose visual representations toward small-target detection.
Their representations are fused into a unified evidence feature, which is subsequently used by Evidence-Guided Context Modulation (ECM) to regulate the scene context extracted by the frozen SAM3 encoder. 
In this way, infrared attribute modeling provides task-specific conditioning information for exploiting pretrained contextual representations during progressive decoding.

\section{Hyperparameter Sensitivity Analysis}
\label{sec:supp_hyperparameters}

We further investigate the sensitivity of AEC to key hyperparameters in Infrared Evidence Modeling (IEM).
Our analysis focuses on the spatial neighborhoods used for contrast and deviation modeling and the scale-space configurations of the LoG-based pathway.
These parameters determine the spatial support and scale coverage of the extracted infrared attribute cues.

\begin{figure*}[t]
    \centering
    \includegraphics[width=\textwidth]
        {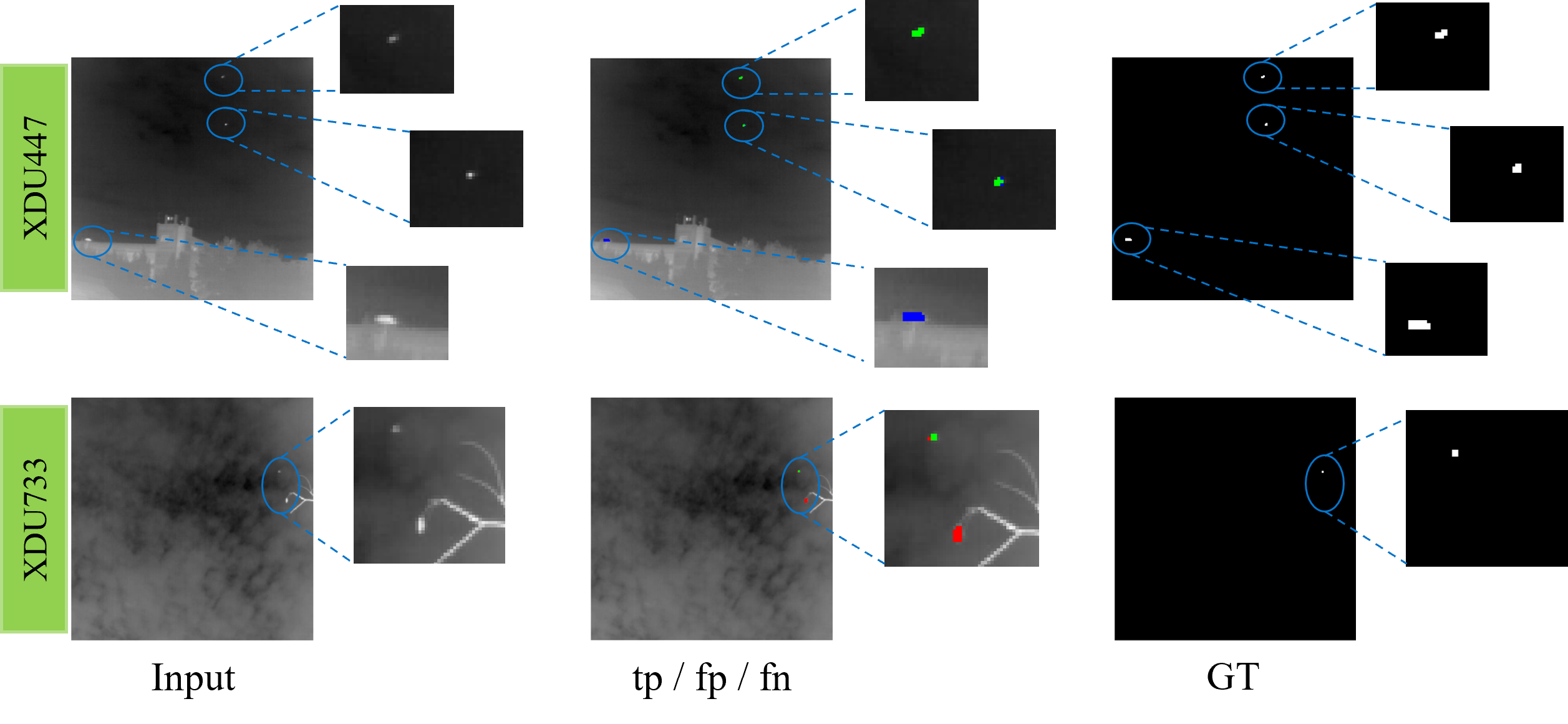}
    \caption{
        \textbf{Failure cases of AEC on IRSTD-1K.}
    Rows correspond to XDU447 and XDU733.
    Columns show the infrared input, an error overlay comparing
    the AEC prediction with the ground truth, and the ground-truth mask.
    Green, red, and blue pixels denote true positives, false positives,
    and false negatives, respectively.
    Blue outlines and dashed lines indicate the regions enlarged
    in the insets. Corresponding insets use identical crop coordinates.
    XDU447 illustrates a missed target near a building boundary,
    while XDU733 shows an additional prediction near a thin,
    branch-like background structure.
    }
    \label{fig:supp_failure_cases}
\end{figure*}

\subsection{Sensitivity to Spatial Neighborhoods}
\label{sec:supp_spatial_params}
The Contrast expert characterizes local prominence through multiple annular neighborhoods, while the Deviation expert estimates background statistics from surrounding regions.
Both operations depend on the spatial support used to describe local target-background variations.

We examine different neighborhood configurations while retaining the remaining components of AEC and the training protocol.
The default Contrast configuration uses $(o,r)\in\{(3,1),(7,3),(11,5)\}$, whereas the Deviation expert adopts $(31,21)$, $(17,11)$ and $(7,5)$ for its three background-statistics levels.

As shown in Table~\ref{tab:supp_spatial_sensitivity}, the default neighborhood configurations achieve the best overall performance for both experts.
For the Contrast expert, reducing and expanding the annular windows decrease IoU by 0.67 and 1.10 percentage points, respectively.
Meanwhile, $F_a$ increases from 12.66 to 19.10 and 23.57.
Smaller neighborhoods provide a more restricted background reference, whereas larger neighborhoods may incorporate heterogeneous background structures, reducing the effectiveness of local contrast modeling.

The Deviation expert shows greater sensitivity to neighborhood configurations.
The reduced and expanded settings decrease IoU by 1.24 and 1.62 percentage points, respectively, while increasing $F_a$ to 22.90 and 26.74.
Since deviation modeling relies on local background statistics, the estimation range affects the background reference and normalized deviation responses.
A restricted neighborhood may provide insufficient background information, while an excessively large one may introduce variations from unrelated structures.
Although $P_d$ remains relatively high across these settings, the changes in IoU and $F_a$ indicate that appropriate neighborhood selection is important for reliable target-background discrimination.
Overall, the default configurations provide a favorable balance between local attribute sensitivity and background characterization.

\subsection{Sensitivity to LoG Scales}
\label{sec:supp_scale_params}
The Scale expert employs scale-normalized Laplacian-of-Gaussian filters to characterize local structures at different spatial scales.
The default configuration uses six scales, $\boldsymbol{\sigma} =\{0.8,1.2,1.8,2.7,4.0,6.0\}$.

We examine the influence of scale-space sampling by adjusting the scale range while keeping the number of LoG filters fixed.
Specifically, each scale is multiplied by a common factor $\alpha$, such that $\sigma_j'=\alpha\sigma_j$.
The remaining components of AEC and the training protocol are kept unchanged.

\begin{table}[htbp]
\centering
\caption{
    Sensitivity to LoG scale configurations
    on IRSTD-1K.
    The six scales are defined by
    $\sigma_j'=\alpha\sigma_j$.
    IoU, nIoU, and $P_d$ are reported in \%,
    and $F_a$ in units of $10^{-6}$.
}
    \label{tab:supp_log_sensitivity}
    \small
    \setlength{\tabcolsep}{3.8pt}
    \renewcommand{\arraystretch}{1.10}
    \begin{tabular}{lccccc}
        \toprule
        \textbf{Setting}
        & $\alpha$
        & IoU$\uparrow$
        & nIoU$\uparrow$
        & $P_d\uparrow$
        & $F_a\downarrow$ \\
        \midrule
        Reduced
        & 0.75
        & 73.32
        & 71.03
        & 95.47
        & 20.77 \\

        Default
        & 1.00
        & \textbf{74.13}
        & \textbf{71.92}
        & \textbf{95.87}
        & \textbf{12.66} \\

        Expanded
        & 1.25
        & 73.08
        & 70.87
        & 95.21
        & 22.90\\
        \bottomrule
    \end{tabular}
\end{table}

Table~\ref{tab:supp_log_sensitivity} reports the sensitivity to different LoG scale ranges.
The default configuration achieves the highest IoU of 74.13 and the lowest $F_a$ of 12.66.
Reducing the scale factor to $\alpha=0.75$ decreases IoU to 73.32 and increases $F_a$ to 20.77.
Expanding the scale factor to $\alpha=1.25$ further reduces IoU to 73.08, with $F_a$ increasing to 22.90.

These results highlight the importance of appropriate scale coverage for infrared attribute modeling.
Smaller LoG scales emphasize fine local structures, which may increase responses to high-frequency background variations. Conversely, larger scales capture broader spatial patterns but may be less suitable for extremely compact targets.
The default configuration provides a balanced coverage of fine and coarse structures, achieving the best overall performance among the evaluated scale settings.

Its superior performance across the evaluated metrics supports the adopted scale configuration.

\section{Limitations and Future Directions}
\label{sec:supp_limitations}
AEC uses infrared attribute evidence to guide the use of pretrained scene context for small-target discrimination.
Local contrast, background-relative deviation, and scale-dependent responses provide target-related cues, while similar attributes can also arise from background structures.
The surrounding context therefore provides additional information for interpreting these local responses.
ECM implements this interaction through spatially aligned modulation of the output features of the frozen SAM3 backbone, and PED incorporates the resulting context during progressive decoding.

In this formulation, attribute evidence regulates contextual features at corresponding spatial locations.
However, discrimination may also depend on the relationship between a candidate and a nearby structure, including whether a compact response is independent of that structure or forms part of a larger background pattern.
These relationships are conveyed implicitly by the contextual features and subsequent decoding.
The interpretation of a particular candidate--structure relationship therefore depends on its encoding in the fused representation.
This reliance on implicit association may leave residual ambiguity when that relationship is crucial to the decision.

Figure~\ref{fig:supp_failure_cases} presents two failure cases from IRSTD-1K, with enlarged regions showing the candidates and their surrounding structures.
In XDU447, AEC detects the two upper annotated targets but misses the annotated target near the building boundary.
The enlarged infrared region shows that a localized bright response is still visible at the missed location.
This case highlights the need to preserve a true target adjacent to a prominent background structure.
Contextual interpretation needs to retain the distinction between the target and the neighboring boundary, even though they are spatially close.

XDU733 illustrates a complementary outcome.
The annotated target is detected, but an additional prediction appears below it, near the end of a thin, bright, branch-like structure.
This false-positive region has a compact local appearance, while the wider crop reveals the surrounding extended pattern.
Here, the challenge is to determine whether the compact response should be interpreted as an independent target or as part of the surrounding background structure.

These two cases highlight a shared requirement: retaining a true target close to a background structure while rejecting a target-like response associated with a larger background pattern.
Spatial proximity alone cannot distinguish these situations.
The remaining challenge is therefore to interpret local attribute evidence in relation to specific surrounding structures.

Future work will explore evidence-guided spatial association.
Building on the same principle of using infrared attributes to guide contextual interpretation, this extension could learn which contextual regions should inform each candidate and how
their information should be combined.
Relative position, spatial continuity, and consistency across scales could jointly describe these relations.
In particular, the association would aim to distinguish geometric proximity from structural continuity: a candidate can lie close to an edge while remaining distinct from it, whereas a compact response may form part of an extended pattern that becomes apparent in a larger neighborhood.

Such relations could be constructed from the existing frozen SAM3 features and multiscale infrared representations, and incorporated into progressive decoding.
The selected contextual regions could also provide an inspectable intermediate result for analyzing how each candidate is interpreted.
The aim would be to preserve true targets near background boundaries while rejecting local responses associated with background structures.
This direction would extend the current modulation framework toward more explicit modeling of candidate--structure relationships, while retaining the role of attribute evidence in guiding contextual interpretation.

\end{document}